%% file: main.tex
\pdfoutput=1 %
\documentclass[journal]{IEEEtran}

\usepackage[utf8]{inputenc} %
\usepackage[T1]{fontenc}    %
\usepackage{hyperref}       %
\usepackage{url}            %
\usepackage{amsfonts}       %
\usepackage{nicefrac}       %
\usepackage{microtype}      %
\usepackage{lipsum}
\usepackage{amsmath}
\usepackage{amssymb}
\usepackage{comment} %
\usepackage{titlesec}   %
\usepackage{xspace}
\usepackage{ifthen} %
\usepackage[normalem]{ulem}
\titleformat{\paragraph}[runin]{\normalfont\bfseries}{\thesection}{1em}{}[:]
\titlespacing*{\paragraph}
  {1em}                        %
  {}                        %
  {0.5em}                      %

\makeatletter
\def\namedlabel#1#2{\begingroup
    #2%
    \def\@currentlabel{#2}%
    \phantomsection\label{#1}\endgroup
}
\makeatother
\usepackage{graphicx}       %
\usepackage{svg}
\usepackage{adjustbox} %
\usepackage{float} %
\usepackage{subfigure}
\usepackage{tcolorbox}

\tcbuselibrary{breakable} %
\tcbset{
  parbox=false,
  after upper = \setlength{\parskip}{\baselineskip}
  
}

\usepackage{booktabs}       %
\usepackage{multirow,multicol,makecell} %
\usepackage{colortbl} %
\usepackage{arydshln} %

\usepackage{amsthm}
\usepackage{algorithm}
\usepackage{algorithmic}
\theoremstyle{plain}

\theoremstyle{definition}

\theoremstyle{remark}

\usepackage[nolist,nohyperlinks]{acronym}
\newacro{RS}{risk-sensitivity}
\newacro{RS-ToM}{Risk-Sensitive Theory of Mind}
\newacro{ToM}{Theory of Mind}
\newacro{EUT}{expected utility theory}
\newacro{CPT}{Cumulative Prospect Theory}

\newacro{DDQN}{Double Deep Q-Network}
\newacro{QRE}{Quantal Response Equilibria}
\newacro{MARL}{multi-agent reinforcement learning}
\newacro{MARSRL}{multi-agent risk-sensitive reinforcement learning}
\newacro{HAT}{human-autonomy teaming}
\newacro{IRL}{inverse reinforcement learning}
\newacro{PRR}{perceived relational risk}
\newacro{PSR}{perceived situational risk}
\newacro{RTP}{risk-taking propensity}
\newacro{RPS}{Risk Propensity Scale}

\newacro{ICRP}{in-context risk preference}
\newacro{MD}{mean differences}

\newacro{RCR}{Risky Coordination Ring}
\newacro{RMP}{Risky Multi-Path}
\newcommand\cond[1]{%
    \ifthenelse{\equal{#1}{0}}{RS-ToM 1st\xspace}{%
        \ifthenelse{\equal{#1}{1}}{EUT 1st\xspace}{%
            Order}}}
            
\newcommand\partner[1]{%
    \ifthenelse{\equal{#1}{0}}{RS-ToM\xspace}{%
        \ifthenelse{\equal{#1}{1}}{EUT\xspace}{%
            Partner}}}

\newcommand{\ie}[1]{{(i.e., #1)}\xspace}
\newcommand{\eg}[1]{{(e.g., #1)}\xspace}
\newcommand{\dtrust}{$\Delta$Trust\xspace}
\newcommand{\dtrustmag}{$|\Delta \text{Trust}|$\xspace}

\newcommand{\game}{Game\xspace} 

\newcommand{\argmax}{\operatornamewithlimits{argmax}}

\newcommand{\lr}{\alpha}

\newcommand{\notk}{{\mbox{-} k}}
\newcommand{\sdash}{{\mbox{-}}}
\newcommand{\splus}{{\raisebox{.4\height}{\scalebox{.6}{+}}}}

\newcommand{\canidates}{\boldsymbol{\pi}}

\newcommand{\nHrisk}{$N^{H}_{\rho}$\xspace}
\newcommand{\nRrisk}{$N^{R}_{\rho}$\xspace}

\newcommand{\risk}{\rho}

\newcommand{\rev}{}
\newcommand{\revi}{}

\title{ 
Beyond Rational Partners: Aligning with Human Risk-Sensitivity in Human-Autonomy Teams

}

\newcommand{\manuscriptnote}{\thanks{Manuscript received Month Day, Year; revised Month Day, Year.}}
\InputIfFileExists{arxiv/overrides.tex}{}{}
\author{Mason~O.~Smith,~\IEEEmembership{Student Member,~IEEE,}
        and~Wenlong~Zhang,~\IEEEmembership{Member,~IEEE}%
\manuscriptnote%
\thanks{M.~O.~Smith and W.~Zhang are with the School of Manufacturing System and  Networks,  Arizona State University, Mesa, AZ, 85212. 
E-mail: \{mosmith3, wenlong.zhang\}@asu.edu.}%
\thanks{ Claude Opus 4.8 was used for copyediting as well as improvements to clarity and organization of all sections.
}%
\thanks{This research was supported by the Air Force Office of Scientific Research (AFOSR) under award number FA9550-23-1-0283.}
}

\begin{document}

\maketitle

\begin{abstract}

    Human-autonomy teams often rely on human models that treat people as noisy expected-utility maximizers. 
    In risky collaborative settings, however, humans exhibit heterogeneous risk-sensitive preferences that shape both coordination behavior and trust. 
    This paper reports the results of a human-subject study that evaluates 
        adaptation to humans with unknown risk-sensitivity 
        relative to the standard noisy-rationality assumptions. 
    A Risk-Sensitive Theory of Mind (RS-ToM) framework is implemented
        to afford such adaptation by integrating Cumulative Prospect Theory (CPT) 
        within a multi-agent reinforcement learning paradigm. 
    A mixed-effects human-subject study is conducted 
        to compare RS-ToM with a noisy-rational baseline across five layouts in a customized Risky Overcooked environment.
    Results from 39 participants show 
        that RS-ToM produces more positive trust adjustment 
        and higher coordination fluency, particularly for participants with low-to-medium risk propensity. 
    Advantages in team performance were found to be heterogeneous across participants, where risk-averse participants gained and (mildly) risk-seeking participants lost reward under RS-ToM. 
    The main value of RS-ToM therefore lies in process-level outcomes while remaining competitive on reward overall. 
    These findings indicate that
        modeling human risk-sensitivity can support more trustworthy autonomous partners 
        without sacrificing performance in risky collaborative domains.
\end{abstract}

\section{Introduction}
    In many real-world collaborative settings (e.g., search-and-rescue \cite{smith2024research}, autonomous vehicles \cite{Wang2020}, and building evacuation \cite{gao2022integration}), humans and autonomous systems must coordinate under uncertainty, time pressure, and high stakes.
    Effective human--autonomy teaming in these settings requires an autonomous agent to anticipate how its human partner will act.
    The dominant approach models the human as an approximately rational decision-maker who maximizes expected return under \ac{EUT} \cite{briggs2014normative}.
    Under risk and uncertainty, however, humans systematically violate the axioms on which \ac{EUT} rests and exhibit stable, heterogeneous biases \cite{kahneman2013prospect}.
    While such deviations could alternatively be attributed to sources such as limited planning horizon \cite{evans2016learning} or bounded rationality \cite{selten1990bounded}, risk-sensitivity is a salient and consistent bias that is tightly coupled to a human's trust in autonomy \cite{stuck2022importance}.
    A rational model of a human partner is therefore susceptible to ill-conditioning that degrades both team performance and trust in  risky, high-stakes settings where teaming matters most \cite{smith2024wrong, kwon2020humans}.

    \begin{figure}[h]
    \centering
        \includegraphics[width=\linewidth,trim={0 0 0 1.5cm},clip]{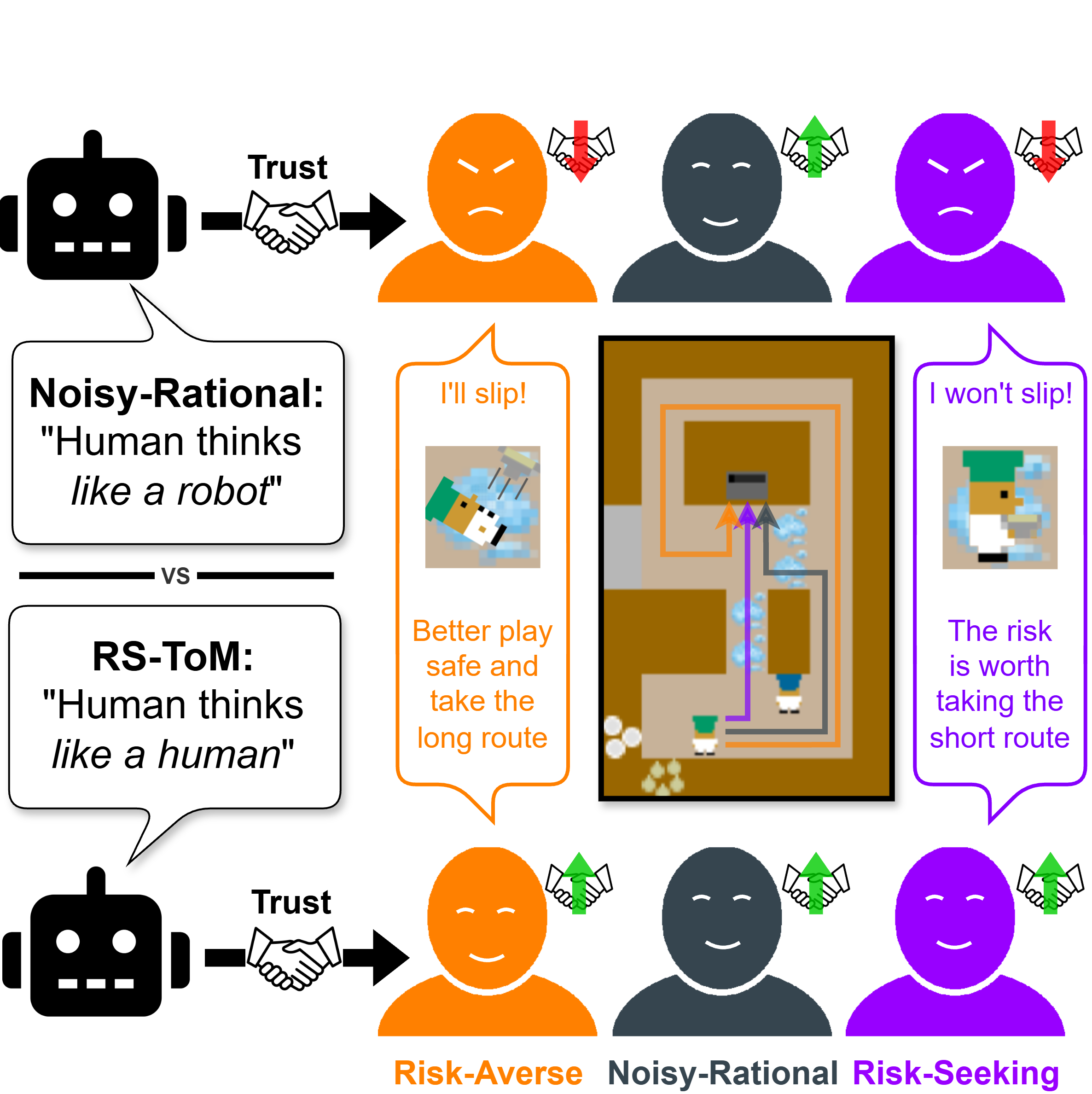}%
    \caption{
    Robot assumptions when collaborating with humans making risk-sensitive decisions (whether to traverse a slippery puddle or not) in \textit{Risky Overcooked} \cite{smith2025risk}. 
    Trust may degrade (red arrow) when a robot incorrectly assumes that humans think as robots do and are noisy-rational actors.
    If a robot deploys the rational strategy (gray arrow), 
        then a risk-averse human that prefers the longer, safe route (orange arrow that avoids puddles) would perceive the robot as ``too risky'' 
        while a risk-seeking human prefers the shorter, risky route that (purple arrow traversing multiple puddles) would perceive the robot as ``too safe.''
    The RS-ToM framework alternatively considers a space of humans with different risk-sensitivities and aligns behavior to improve trust (green arrows) and coordination. 
    }
      \label{fig:intro-figure}
\end{figure}

\input{introduction}

\input{rstom}

      \begin{figure*}[t!]
        \centering
         \includesvg[width=0.99\linewidth]{Figures/Fig_Procedure2.svg}%
        \caption{
         Illustration of the experimental procedure. \rev{(a)} A participant is assigned to the agent Order condition \rev{(as described in Sec.~\ref{sec:procedure})} at the start of the study and then proceeds to complete pre-trial surveys and instructions. 
         \rev{(b)} Repeatedly during this time, they are informed of a deception that their compensation will be based on their performance. 
        \rev{(c)} Depending on their assigned condition, a participant then plays a series of five games with different layouts  with one agent then another five games with the other. 
        \rev{(d)} Between switching agents, participants experience a washout stage  to mitigate carryover effects.
        Before each game, they are queried for their \rev{in context risk preference (ICRP)} which also primes their risk preference. 
        After each game, a trust survey is conducted. 
        The post-trial block was then performed where participants took a relative trust survey, were debriefed, informed of the deception, and uniformly compensated. 
        }
        \label{fig:procedure}
    \end{figure*}

\section{Design of Human Experiments}\label{sec:methods}
    The following section describes the human subject experiments used to comparatively evaluate \ac{RS-ToM} and \ac{EUT}. 
    We will state our hypotheses in Sec.~\ref{sec:hypotheses}, describe participants in Sec.~\ref{sec:participants}, present the interactive environment in Sec.~\ref{sec:risky-overcooked}, and describe the experimental procedure in Sec.~\ref{sec:procedure}.

\subsection{Hypotheses}\label{sec:hypotheses}

    The primary purpose of this study is to show the impact of aligning with human \ac{RS}  (i.e., \ac{RS-ToM}) on team performance, trust dynamics, and coordination fluency. We therefore describe hypotheses relative to a non-adaptive baseline that assumes the human is rational (i.e., \ac{EUT}). A secondary investigation is also conducted to see how these features are moderated by the human's \ac{RS} (e.g., whether risk-averse individuals have greater difference in trust adjustments between \ac{RS-ToM} and \ac{EUT}). Therefore, we propose the following hypotheses: \textit{relative to \ac{EUT}, an \ac{RS-ToM} will...}
        \begin{enumerate} 
            \item[\namedlabel{h:perf}{\textbf{H1}}:] achieve greater team performance.
            \item[\namedlabel{h:cact}{\textbf{H2}}:] achieve greater coordination fluency.
            \item[\namedlabel{h:trust}{\textbf{H3}}:] achieve greater mean trust level.
            \item[\namedlabel{h:dtrust}{\textbf{H4}}:] lead to more positive trust adjustment.
            \begin{enumerate}
                \item[\namedlabel{h:rsdtrust}{\textit{H4.1}}:] more so with risk-averse participants.
    
            \end{enumerate}
            \item[\namedlabel{h:negativity}{\textbf{H5}}:] \rev{have lower overall magnitude of trust adjustments.}
            \item[\namedlabel{h:stabilization}{\textbf{H6}}:] \rev{decrease magnitude of trust adjustments more rapidly.}

        \end{enumerate}

        For \ref{h:perf}, we expect the benefits of mutual understanding and behavioral alignment in RS-ToM to outweigh the cost of coordinating around a locally suboptimal policy, yielding greater team performance.
        Likewise, for \ref{h:cact}, alignment should reduce obstructive or conflicting actions by the autonomous agent, improving coordination fluency. 
        We then expect these performance- and process-level benefits to elicit higher trust levels (\ref{h:trust}) and more positive between-game trust adjustments \dtrust (\ref{h:dtrust}).
        For \ref{h:rsdtrust}, we expect participants with lower risk propensity \ie{more risk-averse} to show a more positive \dtrust under \ac{RS-ToM} relative to \ac{EUT} because of increased \ac{PSR}.
        Although no prior work has directly examined trust adjustment, this is consistent with findings that more risk-averse individuals place greater trust in automation \cite{ferronato2020does, cummings2010supporting}.
      
        The remaining hypotheses concern negativity bias and stabilization \cite{yang2022trust}. 
        We propose that misaligning with a participant's risk-sensitivity is perceived as a failure and aligning
        with it as a success \cite{smith2024wrong}. Negativity bias then implies that alignment failures disproportionately influence trust relative to successful alignment, so we expect the magnitude of between-game trust adjustment \dtrustmag to be greater under the failure proxy, \ac{EUT}, than the success proxy, \ac{RS-ToM}
        (\ref{h:negativity}). 
        Stabilization is instead observed as the contraction of \dtrustmag over time. Because \ac{RS-ToM} aligns
        mental models and execution plans, trust-relevant observations should quickly lose salience as they conform to truster expectations.
        Conversely, \ac{EUT} may produce persistent risk-preference violations that remain salient and continually destabilize trust. We therefore expect \dtrustmag to contract more rapidly under \ac{RS-ToM}
        (\ref{h:stabilization}) over the course of the five games played with each agent.

\subsection{Participants}\label{sec:participants}
    \newcommand{\numparticipants}{39\xspace}
    \newcommand{\numexcluded}{11\xspace}
    \newcommand{\numcollected}{50\xspace}
    \newcommand{\nummale}{19\xspace}
    \newcommand{\numfemale}{20\xspace}
    \newcommand{\aveage}{34.5\xspace}
   
    A total of \numcollected participants, aged between 18 and 65, were recruited globally via the Prolific platform \cite{prolific}.
    Eleven participants were excluded from the analysis due to 
        failed attention checks \ie{provided illogical responses to all four nonsensical survey items during the post-game trust survey; see Fig.~\ref{fig:procedure}(e)}, 
        inactive gameplay \ie{more than 50\% of total gameplay time was spent idle or performing non-productive actions},
        or inconsistent survey responses \ie{
            response agreement: greater survey response variance after \rev{adjusting for reverse coded survey items}; 
            straight lining: response variance less than $0.25$  in more than 50\% of trials.}.
    Final analysis was conducted with \numparticipants participants (\nummale male, \numfemale female; mean age = \aveage).
    This study was approved by Arizona State University's Institutional Review Board (STUDY00022021).

\subsection{The
 Risky Overcooked Environment}\label{sec:risky-overcooked}
    This study uses Risky Overcooked \cite{smith2025risk} to evaluate coordination and alignment with risk-sensitive human partners.
    This environment was chosen due to its requirements for shared mental models, interdependence between teammates, optional reliance on one's partner, and environmental risk with explicitly defined prospects. An illustration of Risky Overcooked and the five layouts used in this study can be found in Fig.~\ref{fig:procedure}(c).

    Here, two agents are tasked to cook onion soup by completing three subtasks: (1) delivering three \textit{onions} to a \textit{pot} to initiate cooking, (2) bringing a \textit{plate} to the pot to receive a \textit{plated soup}, and (3) delivering the plated soup to a \textit{delivery window} for a reward of $r_{soup}$. 
    Agents can carry one object at a time, place objects on counters, and cannot pass through each other when colliding.
    Agents must also consider puddle states, which have a $p_{\risk}$ chance of causing an agent to slip and lose their held resource.
    Similarly, a small timestep penalty $r_{tc}=-0.2$ is added to frame lack of timely execution as forgone gains (i.e., losses).
    Thus, the risky decision being made is between routing choices that favor shorter, risky paths that traverse puddles or longer, safer paths that incur more time-cost.
    For example, risk-averse teams tend to avoid puddle states, while risk-seeking teams are more willing to traverse them.

\subsection{Procedure}\label{sec:procedure}
    
    Upon arrival, participants were randomly assigned to an Order condition  (Fig.~\ref{fig:procedure}(a)). 
    After consenting, participants reported their sex and age, and completed a baseline measure of risk-sensitivity using the \ac{RPS}~\cite{meertens2008measuring}. 
    During consent and instruction stages they were repeatedly informed of a deception that their compensation (up to \$15) would depend on in-game performance (Fig.~\ref{fig:procedure}(b)) . 
    \rev{This deception was implemented to elicit authentic perceptions of risk and vulnerability such that failures by the autonomous agent carried meaningful perceived consequences for participants; a necessary condition for trust.  During debriefing, participants were informed that they would receive the maximum compensation of \$15 regardless of performance.}
    
    Participants then proceeded through an interactive tutorial that demonstrated alternative strategies (traverse puddles, avoid puddles, or pass objects over counters), game objectives, and controls. Tutorials served both to familiarize participants with the task and to function as a competency check. %
    
    Then, participants played five games with the first partner in a randomized layout order (Fig.~\ref{fig:procedure}(c)). 
    Prior to each game they were shown a preview of the upcoming Risky Overcooked layout and asked to choose one of three routing options corresponding to their \ac{ICRP} (three levels: risk-averse, rational, risk-seeking). 
    \rev{This was done to both 
        cross-validate the \ac{RPS} measure score with behavioral risk-taking and 
        serve as a priming stage to anchor them into their preferred risk-sensitive strategy. }
    During each trial we logged continuous agent trajectories (human and partner), per-trial team reward, and task-relevant interaction events. Immediately after each game participants completed a modified Trust Perception Scale~\cite{schaefer2016measuring} to assess perceived trustworthiness of their partner.
    In four of the ten games, the post-game survey included additional nonsensical items that functioned as attention checks (Fig.~\ref{fig:procedure}(e)).
    
    After completing the first block of five games, participants entered a brief washout stage: they were instructed to evaluate the second partner independently of the first and were required to answer a multiple-choice question confirming comprehension before proceeding (Fig.~\ref{fig:procedure}(d)). Participants then completed five games with the second partner using the same procedures (randomized layout order, in-context risk preference selection, task performance, post-game trust scale).
    
    Immediately following the tenth game, participants completed a comparative survey that asked them to rate the same trust items on a relative scale (partner 1 vs. partner 2), yielding a direct between-partner trust comparison. Participants were then debriefed, told the true compensation procedure, redirected to the recruiting platform, and  awarded the maximum compensation.

    \subsection{Measures}\label{sec:analysis}

    \textbf{Measure of Risk-Sensitivity.}
    We proposed using correlation analysis to cross-validate the pre-trial \ac{RPS} measure, \ac{ICRP}, and the number of risks taken by the human \nHrisk during gameplay. We assert that either \ac{RPS} or \ac{ICRP} is a valid measure if one or both correlate strongly with \nHrisk.  As detailed in Sec.~\ref{sec:results-ICRP}, we find \ac{ICRP} to be the best measure of risk-sensitivity and exclude \ac{RPS} as a measure in this design. 

    \textbf{Risk-Sensitive Alignment.}
    Then, we validate whether \textit{risk-sensitive alignment} is truly taking place with \ac{RS-ToM} by comparing the number of agent risks \nRrisk and \nHrisk with our measure of human risk-sensitivity.
    We assert that alignment took place if 1) the human is allowed to follow their preferred risk tolerance \ie{\nHrisk$\propto$ ICRP} and 2) the agent adapts its risk-taking to match the human's \ie{\nRrisk$\propto$ ICRP}.

    \textbf{Team Performance.}
    In Risky Overcooked, team performance will be evaluated using the \textit{cumulative reward of the team} $\Sigma r$.
    The time-cost penalty  $r_{tc}$  is excluded from $\Sigma r$ so that team reward is non-negative, simplifying analysis.

    \textbf{Coordination Fluency.} 
    We will define coordination fluency is the ``coordinated meshing of joint activities of members of a well-synchronized team''~\cite{hoffman2019evaluating}  and will be evaluated with \textit{concurrent activity} (C-ACT) defined as the proportion of task time where both agents are active simultaneously. A high C-ACT indicates a fair work balance and good synchronization of strategies. In Risky Overcooked, an agent is considered inactive while remaining in the same state or taking actions that return them to that state \ie{no progress was made}.
    
    \textbf{Trust and Trust Adjustment.} 
    The self-reported {trust} survey collected at the end of each game was used to evaluate the trustworthiness of an agent at that moment. 
    The difference in trust scores between sequential games $\Delta Trust_{t}=Trust_{t} - Trust_{t-1}$ was used to compute trust adjustments. Trust adjustment was not computed between games where a new agent was introduced. Therefore, each participant provided eight total \dtrust values.
    Notably,  \dtrust can be observed by interaction effects with \game while trust level excludes \game. \revi{Additionally, we adapted this same trust survey to be on a scale from first partner to second partner instead of level of absolute agreement with each Likert scale item. Collected after completion of all trials, this provides us with a retrospective measure of relative trust between agents.}

    \textbf{Negativity and Stabilization.}
    To characterize negativity and stabilization, we adopt the approach in \cite{yang2022trust} and compute the magnitude of trust adjustments \dtrustmag. 
    While the naturalistic interaction of the present study prevents formal definition of ``failure'' and ``success'' necessary for negativity bias, we adopt a modified definition that presupposes \ac{RS-ToM} serves as a proxy for success and \ac{EUT} for failure.
    This is reasonable so long as 1) RS-ToM did in fact align with participants' risk preferences and 2) alignment was viewed favorably (i.e., produced more positive trust adjustment).
    These assumptions are satisfied using the results in Secs.~\ref{sec:results-ICRP} and \ref{sec:results-trust}. Thus, in this context, negativity bias more aptly describes failing to align to human risk-sensitivity as having more influence on trust than successfully aligning to it.
    Stabilization follows a more traditional definition and is observed by decreasing \dtrustmag over time. However, we did not consider stabilization across all $10$ games as stabilization refers only to ``with[in] the same autonomous agent'' \cite{yang2022trust}.
    Similar to trust and trust adjustment, negativity bias will be evaluated through  \dtrustmag effects excluding \game while stabilization will be evaluated with effects including \game.

    \subsection{Analysis}
    In summary, we have between-subjects factors: 
        \cond{} (\cond0, \cond{1}), sex,
        and human risk-sensitivity.
    Within-subject factors include 
        \partner{} (RS-ToM, EUT) 
        and \game number ($g\in \{1,...,5\}$). 
    Additionally, we have covariates of ICRP and age.     
    These factors are used for significance testing our dependent variables detailed in Sec.~\ref{sec:analysis}. 
    \rev{For testing, we used a repeated-measures ANCOVA where contrasts were performed with assumed polynomial order ``$k$'' for the time-series variable \textit{\game}. Only linear $k=1$ and quadratic $k=2$ assumptions were tested, denoted by f\textsuperscript{k}(\game).}
    For reward and coordination fluency, we did not test the full set of three-way interaction effects of \partner{} $\times$ \game with ICRP or \cond{} factors. 
    Those higher-order terms were of limited substantive interest because they primarily reflect how reward and C-ACT co-vary over time through skill acquisition and learned coordination conventions, rather than the central question of whether RS adaptation changes team outcomes. 
    Restricting these tests also helps limit inflation of Type I error from evaluating a large number of marginal higher-order effects.
    When relevant, results may be reported in \ac{MD} between \ac{RS-ToM} and \ac{EUT} \ie{\ac{RS-ToM} - \ac{EUT}} to highlight relative benefit. For all contrasts, the assumption of sphericity was not violated in any analysis (all Mauchly's tests p > 0.05)\footnote{%
        Risk-sensitive alignment: $\chi^2(9)=6.79, p=0.659$; 
        team performance $\chi^2(9)=13.26, p=0.15$; 
        coordination fluency: $\chi^2(9)=9.04, p=0.43$; 
        trust and trust adjustment: $\chi^2(9)=8.22, p=0.51$; 
        negativity and stabilization: $\chi^2(5)=9.9, p=0.078$.
        }.

\section{Results}\label{sec:results}
    \newcommand{\figvspace}{}
    \rev{This section presents the study results.
        Upon inspection of the human's baseline risk-sensitivity,
        we discovered inconsistencies between pre-trial and in-context measures. Thus, we first present these results in Sec.~\ref{sec:results-ICRP} and rationale for selecting our measure of human risk-sensitivity.
        Following this, results validating RS-ToM alignment are given in Sec.~\ref{sec:results-nrisk}.        
        Then, we present results for team performance (Sec.~\ref{sec:results-reward}), coordination fluency (Sec.~\ref{sec:results-cact}), trust, and trust adjustment (Sec.~\ref{sec:results-trust}) where tabulated results for significance testing can be found in Table~\ref{tab:results-all}.
         \rev{For brevity, we do not reporting age and sex as no significant third order or less effects were found. }
    }

\subsection{Measuring Risk-Sensitivity}\label{sec:results-ICRP}

    To evaluate trust across participants with differing risk-sensitivity profiles, a baseline measure is required.
    \rev{We require this measure to satisfy two properties: (1) \textit{validity}, in that it accurately reflects a participant's true risk-sensitivity; and (2) \textit{differentiability}, in that it distinguishes trust dynamics across individuals of different risk-sensitivities. We initially intended to use the pre-trial \ac{RPS} score~\cite{meertens2008measuring} and an \ac{ICRP} score as cross-validated measures, but the two exhibited near-zero correlation ($r=0.01$), indicating that they are essentially orthogonal and do not capture a common construct. We therefore selected a single measure for the subsequent analysis. To do so, we correlated each measure with two quantities: the mean number of human risks taken per game (\nHrisk), which bears on validity, and the mean \dtrust, which bears on differentiability. To avoid confounds introduced by \partner{} type, we conducted each analysis separately within the \ac{RS-ToM} and \ac{EUT} partners.}
    
    \rev{
    Correlation with \nHrisk was high and consistent across \partner{} types for \ac{ICRP} (\ac{RS-ToM}: $r=0.77$; \ac{EUT}: $r=0.60$), but weak for \ac{RPS} (\ac{RS-ToM}: $r=-0.24$; \ac{EUT}: $r=0.02$). 
    Neither measure correlated strongly with \dtrust, with similarly weak correlations for \ac{ICRP} (\ac{RS-ToM}: $r=-0.24$; \ac{EUT}: $r=0.03$) and \ac{RPS} (\ac{RS-ToM}: $r=-0.15$; \ac{EUT}: $r=0.12$). We therefore conclude that \ac{ICRP} is the more valid measure of human risk-sensitivity, as it better captures observable risk-taking without meaningfully degrading the characterization of risk-sensitivity.}
    
    \rev{Although we treat \ac{ICRP}  $\in[-1,1]$ as a continuous covariate in our statistical tests, we visualize significant interaction effects by plotting means across low-, medium-, and high-\ac{ICRP} clusters.  A k-means \cite{sinaga2020unsupervised} clustering procedure was used to find cluster centers of $-0.7$ for low ($N=21$), $-0.2$ for medium ($N=10$), and $0.3$ for high ($N=8$) \ac{ICRP}.
    The high-\ac{ICRP} cluster corresponds to only mildly risk-seeking behavior on an absolute scale; for brevity, we refer to these participants as ``risk-seeking'' in a relative sense. These observations are consistent with prior findings that humans tend toward risk-averse behavior~\cite{tversky1992advances}.}

\subsection{Risk-Sensitive Alignment}\label{sec:results-nrisk}

  \begin{figure}[t!]
        \includesvg[width=0.99\linewidth]{Figures/Fig_nrisks.svg}%
        \caption{Risk alignment results.
        Shows the the Partner $\times$ ICRP effect at three different levels of risk-sensitivity for
        (a) the number of agent risks \nRrisk ($p= 0.05$) and
        (b) the number of human risks \nHrisk ($p= 0.007$ for Partner main effect) taken during each game. 
        Error bars report one standard error. 
        }%
        \label{fig:result-nrisks}
    \end{figure}
    
\rev{
    Significant comparison data and selected contrasts can be found in Fig.~\ref{fig:result-nrisks}.
    There was a significant main effect of \partner{} $F(1,34) = 4.19$, $p= 0.05$ with a $M=5.99$ for \ac{RS-ToM} and $M=7.15$ for \ac{EUT}.
    There was also a significant effect of \partner{} while controlling for ICRP $F(1,34) = 4.87$, $p= 0.034$ with mean differences between \ac{RS-ToM} and \ac{EUT} being
        \textit{\ac{MD}} $={-1.95}$ for Low, 
        \textit{\ac{MD}} $={-1.53}$ for Medium, and 
        \textit{\ac{MD}} $={0.18}$ for High ICRP.
    Here,  there was a significant main effect of \partner{} $F(1,34) = 8.18$, $p= 0.007$ with a $M=5.19$ for \ac{RS-ToM} and $M=6.42$ for \ac{EUT}.
}

\subsection{Team Performance}\label{sec:results-reward}

    Significant comparison data and selected contrasts can be found in Fig.~\ref{fig:result-perf}.
    There were no significant interaction effects with \game.
    There was a significant effect of \partner{} while controlling for ICRP on reward $F(1,34) = 4.6$, $p= 0.04$ with mean differences between \ac{RS-ToM} and \ac{EUT} being
        \textit{\ac{MD}} $={5.0}$ for Low, 
        \textit{\ac{MD}} $={1.5}$ for Medium, and 
        \textit{\ac{MD}} $={-4.8}$ for High ICRP.
    Additionally, there was a significant effect of \partner{} $\times$ \cond{} on reward with $F(1,34) = 13.9$, $p<0.001$ where the mean rewards
        are $M=42.73$ (\ac{RS-ToM}) and $M=41.69$ (\ac{EUT}) when an agent is the first interacting partner and $M=46.44$ (\ac{RS-ToM}) and $M=48.77$ (\ac{EUT}) when it is the second interacting partner.

    \begin{figure}[t!]
        \includesvg[width=0.99\linewidth]{Figures/Fig_reward2.svg}%
        \caption{Reward results. 
        (a) Shows the Partner $\times$ Order effect on reward ($p<0.001$) and
        (b) shows the Partner $\times$ ICRP effect ($p= 0.04$) at three different levels of risk-sensitivity.
        Filled circles indicate first partner interaction and unfilled circles indicate second partner interaction. 
        Error bars report one standard  error.
        }%
        \label{fig:result-perf}
        \figvspace
    \end{figure} 
     \begin{figure}[t!]
        \centering
         \includesvg[width=0.99\linewidth]{Figures/Fig_cact3.svg}%
        \caption{C-ACT results.
            (a) Shows the Partner $\times$ Order ($p<0.001$) and 
            \revi{(b) shows the Partner $\times$ ICRP ($p=0.47$) on effect on C-ACT}.
            In (a), filled circles indicate first partner interaction and unfilled circles indicate second partner interaction. 
            Error bars report one standard error.
            }%
        \label{fig:result-cact}
        \figvspace
    \end{figure}

\subsection{Coordination Fluency}\label{sec:results-cact}

    Significant comparison data can be found in Fig.~\ref{fig:result-cact}(a).     
    There was a significant effect of \partner{} $\times$ \cond{} on C-ACT $F(1,34) = 21.64$, $p<0.001$ where the mean values are 
        $M=0.28$ (\ac{RS-ToM}) and $M=0.28$ (\ac{EUT}) when an agent is the first interacting partner and 
        $M=0.33$ (\ac{RS-ToM}) and $M=0.30$ (\ac{EUT}) when they are the second interacting partner.

\subsection{Trust and Trust Adjustment}\label{sec:results-trust}

    Significant comparison data and selected contrasts can be found in Fig.~\ref{fig:result-trust}.
    No significant effects were observed for trust without \game.
    Thus, all significant results refer to \dtrust.
    A within-subject contrast showed a significant interaction effect of \partner{} $\times$ \game (quadratic) on trust $F(1, 34) = 5.09, p = 0.03$. 
    This interaction was moderated by \ac{ICRP}  $F(1, 34) = 5.50, p = 0.03$.
    To investigate the impact of \ac{ICRP} on trust adjustment, the interaction between \partner{} and \ac{ICRP} clusters on \dtrust was computed --- this discounts the quadratic relationship but is a useful summary statistic --- where \ac{RS-ToM} maintained higher trust adjustments as seen by the \ac{MD} in low (\ac{MD}$=2.32$), medium (\ac{MD}$=0.12$), and high (\ac{MD}$=0.02$) clusters.
    A univariate test on relative trust scores collected at the end of the experiment reveals a significant quadratic relationship between Partner $\times$ ICRP $F(1, 34) = 10.23, p = 0.003$  where \ac{RS-ToM} received a higher relative trust score as seen by the \ac{MD} in low (\ac{MD}$=2.85$), medium (\ac{MD}$=-0.70$), and high (\ac{MD}$=0.38$) clusters.
    No other significant effects were observed.

\begin{figure}[h!]
        \raggedright  
         \includesvg[width=0.96\linewidth]{Figures/Fig_trust3.svg}
        \includesvg[width=0.99\linewidth]{Figures/Fig_dtrust3.svg}%
        \caption{Trust  results.
        (a) Shows trust over time for all 10 games played in a trial which 
        \revi{cumulatively captures the Partner $\times$ f\textsuperscript{2}(\game) effect ($p=0.03$)}. 
        The bottom row shows 
            the Partner $\times$ ICRP effect at three different levels of risk-sensitivity for
            (b) relative trust scores (positive values imply RS-ToM is more trustworthy) ($p = 0.003$),
            and (c) trust adjustment Partner $\times$ f\textsuperscript{2}(\game) $\times$ ICRP ($p=0.03$).
        Filled circles indicate first interacting partner and unfilled circles indicate second interacting partner. 
        For (a) and (b), solid lines indicate the RS-ToM 1st condition while dotted lines indicate the EUT 1st condition. 
        Error bars report one standard error.     
        }%
        \label{fig:result-trust}
        \figvspace
    \end{figure}
    
\begingroup
\setlength{\tabcolsep}{4pt} %
    \begin{table*}[t!]\centering
        \scriptsize
    \caption{Within-Subject Contrasts for Selected Performance, Coordination Fluency, Trust Tests}\label{tab:results-all}
    \resizebox{\textwidth}{!}{ %
    \begin{tabular}{l@{}l@{}lcccccccccccccccccccc}\toprule
        & & &\multicolumn{4}{c}{Reward} & \quad &\multicolumn{4}{c}{C-ACT} &\quad &\multicolumn{4}{c}{Trust} &\quad &\multicolumn{4}{c}{\dtrustmag} \\\cmidrule{4-7}\cmidrule{9-12}\cmidrule{14-17}\cmidrule{19-22}
        Source & & &df &MS &F &sig & &df &MS &F &sig & &df &MS &F &sig & &df &MS &F &sig \\\midrule
        \partner{} & & &1 &330 &1.7 &0.20 & &1 &0.01 &1.55 &0.22 & &1 &3.1 &0.65 &0.43 & &1 &2.48 &0.73 &0.40 \\
        \partner{} &$\times$ ICRP & &\textbf{1} &\textbf{895} &\textbf{4.6} &\textbf{0.04} & &{1} &{0.00} &{0.54} &{0.47} & &1 &5.3 &1.12 &0.30 & &1 &4.93 &1.44 &0.24 \\
        \partner{} &$\times$ \cond{} & &\textbf{1} &\textbf{2678} &\textbf{13.9} &\textbf{<.001} & &\textbf{1} &\textbf{0.15} &\textbf{21.6} &\textbf{<.001} & &1 &0.1 &0.01 &0.92 & &1 &0.02 &0.01 &0.94 \\
        \partner{} &$\times$ f\textsuperscript{1}(Game) & &1 &621 &1.3 &0.27 &\textbf{} &1 &0.03 &2.74 &0.11 &\textbf{} &1 &10.0 &2.37 &0.13 &\textbf{} &\textbf{1} &\textbf{20.5} &\textbf{7.14} &\textbf{0.01} \\
        \partner{} &$\times$ f\textsuperscript{2}(\game) & &1 &939 &1.7 &0.20 & &1 &0.03 &2.61 &0.12 & &\textbf{1} &\textbf{22.4} &\textbf{5.09} &\textbf{0.03} & &1 &4.37 &1.27 &0.27 \\
        \partner{} &$\times$ f\textsuperscript{1}(\game) &$\times$ ICRP &- &- &- &- &\textbf{} &- &- &- &- &\textbf{} &1 &0.0 &0.00 &1.00 &\textbf{} &\textbf{1} &\textbf{31.8} &\textbf{11.1} &\textbf{0.002} \\
        \partner{} &$\times$ f\textsuperscript{2}(\game) &$\times$ ICRP &- &- &- &- & &- &- &- &- & &\textbf{1} &\textbf{24.2} &\textbf{5.50} &\textbf{0.03} & &1 &5.81 &1.69 &0.20 \\
        \partner{} &$\times$ f\textsuperscript{1}(\game) &$\times$ \cond{} &- &- &- &- & &- &- &- &- & &1 &9.37 &2.21 &0.15 & &1 &2.77 &0.97 &0.33 \\
        \partner{} &$\times$ f\textsuperscript{2}(\game) &$\times$ \cond{} &- &- &- &- & &- &- &- &- & &1 &10.8 &2.45 &0.13 & &1 &2.23 &0.65 &0.43 \\
        \bottomrule
        \end{tabular}
        }
    \end{table*}
\endgroup

        \subsection{Negativity and Stabilization}\label{sec:results-negstab}
        No significant effects were observed for trust without \game.
        A within-subject contrast showed a significant interaction effect of \partner{} $\times$ \game (linear) on \dtrustmag $F(1, 34) = 7.14, p = 0.01$ with mean slopes of
            $M=-0.24$ for RS-ToM 
            and $M=0.09$ for EUT. 
        This interaction was moderated by \ac{ICRP}  $F(1, 34) = 11.10, p = 0.002$ with mean differences in slopes between \ac{RS-ToM} and \ac{EUT} being
            \textit{\ac{MD}} $={-0.61}$ for Low, 
            \textit{\ac{MD}} $={0.09}$ for Medium, and 
            \textit{\ac{MD}} $={-0.98}$ for High ICRP.

\section{Discussion}\label{sec:discussion}

\input{discussion}

\subsection{Limitations} \label{sec:limitations}

    ICRP is useful experimentally \rev{as it provides a valid representation of participant risk-taking}, but it also limits ecological validity and may make the inference problem easier than in natural deployment. Asking participants to choose among three route styles before every game 
    likely stabilizes their strategy within each game, a consistency that may not hold in the real world.
    Additionally, future studies may vary \ac{PRR} and \ac{PSR} by varying agent roles and stakes for a more nuanced characterization of trust dynamics under risk. Similarly, ICRP  skewed towards risk aversion, which limited analysis of individuals with more pronounced risk-seeking tendencies. Future studies may intentionally pre-screen individuals to balance the population between risk-averse and seeking participants.

    The discrete set of Risky Overcooked strategies is helpful in clearly showing RS-ToM's ability to adapt to risk-sensitive partners, as three candidate policies are sufficient for describing these high-level behaviors. However, this may be insufficient for more complex tasks. While the resolution of candidate policies within RS-ToM can arbitrarily scale to task requirements, meta-model methods that can continuously interpolate between candidates \cite{hong2023learning} or transfer learning \cite{weiss2016transfer} may be a promising direction for tractably scaling \ac{RS-ToM}.

\section{Conclusion}\label{sec:conclusion}
    
    In this paper, we appied a Risk-Sensitive Theory of Mind (RS-ToM) that infers and adapts online to a partner's unknown risk-sensitivity without a data prior, and evaluated it against a noisy-rational baseline in a human-subject study across five Risky Overcooked layouts. 
    RS-ToM demonstrated the ability to promote 
        more positive trust adjustments,
        faster trust stabilization, 
        more robust coordination fluency, 
        and remained competitive on overall team performance. 
    As such, the value of risk modeling is mostly in process-level, rather than in performance-level, outcomes where gains were heterogeneous across risk profiles 
    and primarily benefited individuals with low-to-medium risk propensity
    Thus, these results imply that an agent endowed with an \ac{RS-ToM} would be more trustworthy and fluent when paired with human partners.

\bibliographystyle{IEEEtran}
\bibliography{references}

\appendices

\end{document}

%% file: arxiv/overrides.tex
\renewcommand{\manuscriptnote}{\thanks{This work has been submitted to the IEEE for possible publication.
  Copyright may be transferred without notice, after which this version may no longer be accessible.}}
\svgsetup{inkscape=false}

%% file: introduction.tex
Recognizing this, a line of work has emerged that models human decisions under risk with \ac{CPT} \cite{tversky1992advances}, demonstrating that accounting for risk-sensitivity improves behavior prediction and collaboration outcomes \cite{kwon2020humans}, whereas misspecifying it degrades team performance and perceived trustworthiness \cite{smith2024wrong}.
    However, as reviewed in Sec.~\ref{sec:related_work}, existing approaches
        prescribe a fixed risk profile,
        rely on data priors that are costly to collect in risky settings, 
        are restricted to simple tasks by limited theory for learning under risk,
        and lack characterization of post-alignment trust response.         
    This leaves open a specific question: 
        whether \textit{online}, \textit{zero-shot} alignment to human partners of \textit{unknown} risk-sensitivity improves teaming outcomes 
        in sufficiently sophisticated teaming operations.
    Furthermore, we seek to characterize how human responses to such alignment varies with their risk-sensitivity. 
        
    Our prior work \cite{smith2025risk} addressed the prerequisite learning challenges by introducing a \ac{RS-ToM} 
        that trains a space of candidate \ac{CPT} policies offline and
        infers a partner's unknown risk-sensitivity online.
    Simulated results indicated improved performance, coordination fluency, and trust-relevant features relative to an agent that assumes their partner is rational.
    The present work addresses the remaining empirical gap by reporting a human-subject study in which \ac{RS-ToM} serves as a tool to evaluate alignment with risk-sensitive humans in terms of team performance, coordination fluency, and trust.

   In summary, this paper contributes to:
    \begin{itemize}
        \item Evaluation of online adaptation to a partner's unknown risk-sensitivity against a noisy-rational baseline in an interdependent teaming environment, moving \ac{RS-ToM} from prior simulation to real humans.
        \item Empirical characterization of team performance, coordination fluency, trust, and trust dynamics in response to aligning with human risk-sensitivity.
        \item Characterization of how the aforementioned features vary with humans of different risk-sensitivity.
        \item New evidence supporting the use of in situ behavioral measures of risk-sensitivity over self-report measures taken before the experiment.
    \end{itemize}

    The remainder of this paper is organized as follows.
    First, we review related works and identify gaps in Sec.~\ref{sec:related_work}.
    Then, we formulate an \ac{RS-ToM} in Sec.~\ref{sec:RSTOM}
    and describe the methods used in the human study comparing \ac{RS-ToM} and \ac{EUT} in Sec.~\ref{sec:methods}.
    Results are subsequently presented in Sec.~\ref{sec:results}.
    A discussion of these results and their implications is then provided in Sec.~\ref{sec:discussion}, and concluding remarks are given in Sec.~\ref{sec:conclusion}.

\section{Related Work}\label{sec:related_work}
    We situate this study within four bodies of literature: 
        \ac{ToM} for collaboration, 
        models of risk-sensitive humans, 
        trust--risk relationship, 
        and study of trust dynamics.

\textbf{Theory of Mind.}
    The present work adopts the \ac{ToM} approach, which asserts that other agents hold beliefs, values, and preferences that differ from one's own.
    In collaborative settings, this classically presents itself as reasoning over a discrete set of intentions or subtasks \cite{wu2021coordination} as a compact way to define preferences within the context of a single task.
    Generally, less sophisticated \cite{ruocco2021theory, mou2020would} and less accurate \cite{Che2020, liu2020human} ToMs degrade trust in the robot.
    Fundamentally, \ac{ToM} can be used to frame collaboration as a value alignment problem --- aligning the understanding of the importance \ie{value} of subtasks and processes \cite{yuan2022situ} --- and such alignment has been found to be conditionally beneficial for trust and team performance depending on the type of human and what the agent knows about them \cite{bhat2024evaluating}.
    These studies provide strong evidence that adaptive, mentalizing agents are perceived as more trustworthy,
    but that the benefit may depend on the partner, what the agent knows about the human, and the interaction setting.

\textbf{Collaborating with Risk-Sensitive Humans.}
    Specifically concerning collaboration with risk-sensitive humans, a growing body of work in human--autonomy interaction challenges the rationality assumption in favor of behavioral models that capture systematic human suboptimality.
    In particular, \ac{CPT} \cite{tversky1992advances}, an flexible model of human decisions under risk, has seen growing attention in reinforcement learning \cite{danis2023multi, smith2025risk, kwon2020humans, smith2024wrong}.
    Generally, these studies show the fundamental inability of rational models to predict or interact with risk-sensitive agents in simulation. 
    Notably, \cite{ferreira2021risk} theoretically demonstrates that risk-sensitivity and \ac{ToM} elicit
    heterogeneous equilibria under different assumptions of a partner risk-sensitivity. This provides an analytical explanation for (dis)coordination in this setting.
    This is empirically supported by the human-subject study in \cite{smith2024wrong} where human risk perceptions and correctness of a robot's model of the human were experimentally controlled. Results showed that misspecifying human risk-sensitivity significantly degrades both team performance and perceived trustworthiness. However, whether this degradation is conditioned on the human's risk-sensitivity remained inconclusive. In \cite{kwon2020humans}, the authors showed that  a risk-aware human model yields safer, more efficient collaboration as well as promoted perceptions of trust than a noisy-rational baseline.
    Collectively, these studies establish that modeling risk-sensitivity is beneficial, yet each instantiates the limitations identified above: 
        a fixed risk profile is assumed, 
        data priors containing human risk are required, 
        or task complexity is limited.
    Online alignment to an \textit{unknown} risk-sensitive human had therefore not been evaluated with real participants in a sufficiently sophisticated teaming operation --- the gap the present study addresses.

\textbf{Trust--Risk Relationship.}
    Trust is widely regarded as a precondition for effective human--autonomy teaming \cite{lee1992trust}, and it is inseparable from risk: 
        trust is only meaningful when the truster is vulnerable to some negative consequence \cite{stuck2022importance}, without which trust reduces to mere confidence in the system \cite{li2019no}.
    Every trusting situation therefore affords risk-sensitive decisions to occur.
    The authors of \cite{stuck2022importance} formalize this relationship in an enhanced trust calibration model that distinguishes \ac{PRR}, \ac{PSR}, and \ac{RTP}.
    This characterizes risk not only as a necessary condition for trust, but also as an integral component of how trust is updated and shaped.
    Empirically, individual \ac{RTP} has been linked to trust: individuals with low \ac{RTP} (i.e., risk-averse or pessimistic) report greater trust in autonomous systems \cite{ferronato2020does}, and related work similarly associates lower \ac{RTP} with higher subjective trust \cite{cummings2010supporting}.
    While higher \ac{PRR} correlates with lower trust \cite{stuck2022importance}, the relationship with \ac{PSR} is less clear: \cite{satterfield2017influence} observed that high-stakes settings reduce trusting and reliance behaviors, consistent with risk acting as a moderator between trust attitude and trusting action, whereas \cite{tang2024impact} found no significant relationship between \ac{PSR} and trust, compliance, or propensity to trust.
    Critically, these studies investigate the trust--risk relationship by 
        manipulating (perceived) risk levels and
        the capability of a rational robot.
    Conversely, other studies have investigated trust and \textit{robot} risk-sensitivity \cite{bridgwater2020examining}.
    These approaches are distinct from the present study in that it investigates
        \textit{alignment} of robot and human risk-sensitivity and 
        how human risk-sensitivity conditions the resulting trust adjustments.
    To the authors' knowledge, no other work has conducted a study from this perspective. As such, we focus on \ac{RTP} as the target of this investigation and assume  that elicitation of 
        \ac{PRR} by task processes and 
        \ac{PSR} by compensation procedure
    is sufficiently consistent within partners of similar risk-sensitivity such that we can prescribe them a singular ``risk-sensitive'' phenotype.

\textbf{Studying Trust Dynamics.}
    Trust dynamics are typically studied by treating trust as a latent state evolving with a partner's observed performance \cite{guo2021modeling, yang2022trust}.
    Such models formalize three important properties of trust dynamics:
        \textit{continuity}, referring to dependence on the prior trust state;
        a \textit{negativity bias}, whereby failures depress trust more than successes elevate it;
        and \textit{stabilization} of trust over repeated interaction.
    Similarly, the recency of trust information and the \textit{temporal sequence} of presented automation capabilities appear to be important features \cite{dekarske2024dynamic}.
    We appeal to these properties when interpreting trust adjustment in our results.
    While \cite{guo2021modeling, yang2022trust} evaluated performance-level constructs \ie{performative observations such as reward or success rate}, we additionally consider process-level constructs \ie{``how'' an agent behaves, independent of outcome} \cite{lee2004trust} due to the suspected tradeoff between team performance and positive perceptions of agent processes when following a suboptimal policy.
    For this, we contrast performance against trust dynamics and apply a well-defined process-level measure: \textit{coordination fluency}, which characterizes a well-synchronized meshing of joint activity \cite{hoffman2019evaluating}.
    To the authors' knowledge, no study has previously evaluated performance- and process-level constructs for trust dynamics within the context of risk-sensitive alignment.

%% file: rstom.tex
\section{Risk-Sensitive Theory of Mind}\label{sec:RSTOM}

\rev{An \ac{RS-ToM} equips an agent with three components: 1) \ac{CPT}, a descriptive model of human decision-making under risk that serves as the risk-measure over prospects, 2) a \ac{MARSRL} scheme that trains a space of candidate risk-sensitive policies offline, and 3) online Bayesian inference that aligns the agent to its partner. We briefly present each below, with the detailed formulation available in our prior work \cite{smith2025risk}.}

\rev{\textbf{Risk-Measure:}}
Let $\boldsymbol{\mathcal{X}}$ denote the support of a discrete random variable with probability $p_i$ of having utility $\mathcal{X}_i$ s.t. $\{\mathcal{X}_i,p_i\}\in \boldsymbol{\mathcal{X}}$.
Following \cite{tversky1992advances}, a reference point $b\in(-\infty,\infty)$ defines what is perceived as gains $\mathcal{X}^\splus =\{\mathcal{X}_i:\mathcal{X}_i> b\}$ and losses $\mathcal{X}^\sdash =\{\mathcal{X}_i:\mathcal{X}_i\leq b\}$\rev{, capturing the \textit{framing effect} \cite{tversky1981framing}}. For gains and losses, utility transformations are applied as
\begin{equation} \label{eq:utility-weight}
    \begin{aligned}
        u^\splus(\mathcal{X}_i) = (\mathcal{X}_i-b)^{\eta^\splus};\;
        u^\sdash(\mathcal{X}_i) = \ell |\mathcal{X}_i-b|^{\eta^\sdash}
    \end{aligned}
\end{equation}
\rev{where $\ell\in[0,\infty)$ captures \textit{loss aversion}, asymmetrically weighting losses ($\ell>1$ risk-averse; $\ell<1$ risk-seeking), and $\eta^\splus,\eta^\sdash\in [0,1]$ capture \textit{diminishing sensitivity}; the tendency to perceive differences between large values as less significant than between small values \eg{$\$101-\$100 < \$11-\$1$} \cite{kahneman2013prospect}.}
Probabilities are transformed by the weighting functions
\begin{equation}\label{eq:prob-weight}
    \resizebox{.9\hsize}{!}{$
        w^\splus(p_i) =\frac{p_i^{\delta^\splus}}{(p_i^{\delta^\splus}+(1- p_i)^{\delta^\splus})^{\frac{1}{\delta^\splus}}};\;
        w^\sdash(p_i) =\frac{p_i^{\delta^\sdash}}{(p_i^{\delta^\sdash}+(1- p_i)^{\delta^\sdash})^{\frac{1}{\delta^-}}}
    $%
    }%
\end{equation}
where $\delta^\splus,\delta^\sdash\in [0,1]$ apply inverted S-shaped transformations \rev{that overweight small and underweight large probabilities: the \textit{certainty and pseudocertainty effects} \cite{tversky1989rational}}. The CPT-expectation of $\boldsymbol{\mathcal{X}}$ is then computed with functional $\rho_{cpt}(\boldsymbol{\mathcal{X}})$ following \cite{smith2025risk}.

\rev{\textbf{Learning Risk-Sensitive Policies:}
Candidate policies are trained in a two-agent Markov decision process with joint-states $s\in S$, joint-actions $a\in A$ sampled from the joint-policy $\pi: \pi_k \times \pi_\notk$ of agent $k$ and partner $\notk$, stochastic transitions $\mathbb{P}(s'\mid s,a)$, and reward $r(s,a)$. 
Because transitions are stochastic, the TD-target $\tau_i = r(s,a) + \gamma V(s_i' \mid \pi)$ is itself a prospect where a random variable $\tau_i$ is realized with probability $p_i = \mathbb{P}(s_i'\mid s,a)$, where $V(s'\mid\pi)$ is the next-state value under $\pi$ and $\gamma\in(0,1)$ is a discount factor. Here, we define the support of TD-targets as $\boldsymbol{\tau} \ni \{\tau_i,p_i\}$.
Risk-sensitivity then enters by evaluating this prospect with $\rho_{cpt}$ in place of the standard expectation when updating the quality function}
\begin{equation}\label{eq:cpt-qval-update}
      Q_{cpt}(s,a) \leftarrow Q_{cpt}(s,a) + \lr\Big(
        \rho_{cpt}(\boldsymbol{\tau}) - Q_{cpt}(s,a)\Big)
\end{equation}
\rev{with learning rate $\lr$. All policies remain noisy-rational with respect to their own (biased) evaluations, $\pi(a \mid s)\propto \exp(\lambda Q(s,a))$ with decision temperature $\lambda$. Consequently, \ac{EUT} and \ac{CPT} agents thus differ only in how stochastic rewards are valued, as illustrated in Fig.~\ref{fig:simple-alg}. Training of \ac{MARSRL} then applies the deep Q-learning algorithm as described in \cite{smith2025risk}.}

     \begin{figure}[t]
         \centering
         \includesvg[width=0.99\linewidth]{Figures/Fig_SimpleAlg3.svg}
         \vspace{-0.5cm}
         \caption{Illustration of a simplified training pipeline of MARSRL. Given action $a$ is taken in state $s$, there is a $p_i$ probability of transitioning to $s'_i$. For each $s'_i$, the corresponding TD-target $\tau_i$ is computed and used, alongside $p_i$, to calculate the CPT-value of action $a$. This value is then  used to update agents with CPT-parameterized risk-sensitivity prior to starting training.}
         \label{fig:simple-alg}
     \end{figure}

\rev{\textbf{Inference:}  To enable an agent to align with the risk-sensitive partner, we use Bayesian inference $b(\canidates \mid\mathcal{O}) \propto \mathbb{P}(\mathcal{O}\mid\canidates)b(\canidates)$ over joint-policies $\pi\in\canidates$, where 
        $b(\canidates \mid\mathcal{O})$ is the updated belief over joint-policies after observing the past 10 observations $\mathcal{O}=\Big\{\{s,a_\notk\}_{t-9},...,\{s,a_\notk\}_{t}\Big\}$.
     The artificial agent $k$ then discretely adopts the joint-strategy it believes is most likely subject to $\pi_k\in\argmax_\pi b(\pi|\mathcal{O})$.
}

\rev{\textbf{Summary:} This formulation yields the three properties central to the present study. 
First, behaviors are \textit{cognitively valid}: each CPT parameter maps to a well-documented bias, so a candidate policy's risk-sensitivity is grounded in cognitive psychology rather than fit post hoc. 
Second, \ac{RS-ToM} is \textit{data-free}: because tuning these semantically meaningful parameters produces a wide range of cognitively valid behaviors, a finite candidate set $\canidates$ spanning a space of CPT-parameter priors is sufficient to describe human behavior, removing the costly human-data priors required by prior approaches. The number of candidates needed is task-dependent; for the present work, a risk-seeking $\pi_S$, rational $\pi_0$, and risk-averse $\pi_A$ policy were sufficient. 
Third, alignment is \textit{zero-shot}: with no pre-interaction data on the partner, an \ac{RS-ToM} agent is able to instantly prescribe the most likely candidate policy to describe human behavior. Thus, this avoids the ``warm-up'' period required for online learning approaches affording immediate deployment of personalized, risk-sensitive coordination.}

%% file: discussion.tex
    \textbf{Measuring Risk-Sensitivity.} \rev{
    Section~\ref{sec:results-ICRP} shows a discrepancy between a validated trait risk questionnaire~\cite{meertens2008measuring} and observed risk-taking behaviors. The \ac{RPS} measure completely failed to predict \nHrisk and was nearly orthogonal to \ac{ICRP}. 
    While pre-test measures have their place, the stark contrast between \ac{RPS} and \ac{ICRP} serves as a cautionary tale which argues that we should rely on behavioral and contextual signals rather than solely on one-shot personality measures.}

    \textbf{Risk-Sensitive Alignment.}
    Alignment is assessed against the two criteria defined in Sec.~\ref{sec:analysis}:
    the human follows their preferred risk tolerance, and the robot adapts its risk-taking behaviors to match.
    The first criterion is met by the strong correlation between \nHrisk{}
        and ICRP under both partners as seen by Fig.~\ref{fig:result-nrisks}(b).
    The second is met by the significant \partner{} $\times$ ICRP interaction on \nRrisk{} as seen by Fig.~\ref{fig:result-nrisks}(a).
         We observe that EUT exhibits stable risk-behaviors across ICRP groups, due to its non-adaptive nature, 
         whereas RS-ToM takes fewer risks with risk-averse participants and more as ICRP increases.
    EUT's invariance also serves as an internal control:
        a fixed policy's risk counts do not track the partner's risk-taking,
        so the ICRP-dependence of \nRrisk{} under RS-ToM reflects
        belief-driven adaptation rather than passive coupling to the human's routing.
    Thus, we verify that risk-sensitive adaptation has taken place.

    At first glance, adaptation of \nRrisk{} appears heterogeneous, 
        providing higher alignment with low-to-medium ICRP 
        and converging to similar risk-taking between RS-ToM and EUT at high ICRP.
    However, we believe this is not indicating attenuated adaptation to risk-seeking partners as the distribution of ICRP skews towards risk-averse (mean ICRP $= -0.16$).
    Most directly, this can be used to explain the significant \partner{} main effects for \nRrisk{} showing that RS-ToM took fewer risks than EUT overall
    by means of participants simply being more averse than seeking. 
    Additionally, with a cluster center of $0.3$,
        high ICRP participants are only mildly risk-seeking,  
        where near-rational risk-taking from RS-ToM is the expected output of correctly adapting, not a failure mode.  
    This is consistent with the converging \dtrust results (Sec.~\ref{sec:results-trust}) where the observed difference is near zero for high ICRP individuals.
    Thus, the heterogeneity of RS-ToM's alignment across ICRP and to EUT at high ICRP is most likely attributed to the tendency for humans to be risk-averse \cite{tversky1992advances} than non-adaption of RS-ToM. 
    Significant \partner{} main effects for \nHrisk{} show that humans risked less with RS-ToM. 
    One interpretation of this is that predominantly risk-averse participants were drawn above their preferred risk level to coordinate with EUT \ie{the human bore the burden of alignment} whereas RS-ToM shifts this burden to the agent, letting participants keep their preferred strategy. While this is consistent with the aforementioned risk-averse skew, a significant \partner{} $\times$ ICRP shown by Fig.~\ref{fig:result-nrisks}(b) on \nHrisk{} would be needed to validate this claim.

    \textbf{Team Performance.}
    The results for reward first indicate evidence of skill acquisition where the significant interaction of \partner{} $\times$ \cond{} shows us that the second interacting partner (EUT in the \cond0 condition and \ac{RS-ToM} in the \cond1 condition) performs better. 
    This can be descriptively seen in Fig.~\ref{fig:result-perf}(a) where the unfilled circles maintain higher performance than filled circles. 
    At the same time, the absence of significant \partner{} $\times$ \game interactions suggests that this learning trajectory is not strongly partner-specific. 
    We suspect that this is due to a proportional performance tradeoff between following a biased policy and improved team efficacy with aligned policies. 
    ICRP was found to further moderate performance \revi{(\partner{} $\times$ ICRP)}: more risk-averse participants perform better with RS-ToM, whereas more risk-seeking participants perform better with EUT, as shown in Fig.~\ref{fig:result-perf}(b). 
    \revi{As we did not find a significant main effect for \partner{}}, we find only conditional support for \ref{h:perf} where performance benefits of \ac{RS-ToM} are heterogeneous across participants with different \ac{ICRP}. 
    Taken together, these results suggest that RS-ToM does not universally improve short-run reward. 
    Instead, its value may lie in maintaining competitive performance while improving process-level outcomes.

    \textbf{Coordination Fluency.}
    Similar to reward, we observe a significant \partner{} $\times$ \cond{} effect indicating that C-ACT is generally higher with the second partner \revi{as seen by unfilled circles in Fig.~\ref{fig:result-cact}(a)}. 
    This points to a transfer of coordination routines and skills acquired earlier in the session. 
    Unlike reward, C-ACT is most improved when interacting with \ac{RS-ToM} \textit{after} \ac{EUT}. 
    This can be seen by the asymmetric transfer of C-ACT to the second partner where RS-ToM achieved greater C-ACT than EUT after first partner interaction was completed as seen in Fig.~\ref{fig:result-cact}(a).
    This suggests that the coordination fluency gained when RS-ToM interacted first led to EUT eliciting more brittle coordination routines when it interacted second.
    However, the inverse is not true as \ac{RS-ToM} may align to arbitrarily risk-sensitive strategies that were learned when first interacting with \ac{EUT}.
    \revi{The lack of significant interactions with ICRP in Fig.~\ref{fig:result-cact}(b) suggests that this effect does not depend on risk-sensitivity.}
    While universal support for \ref{h:cact} was not found, results suggest that RS-ToM better at eliciting more fluent coordination once strategies are learned.
    Thus, even when reward differences are limited, this implies RS-ToM lowers coordination costs, reduces cognitive load, and improves robustness \cite{hoffman2019evaluating} when team dynamics change or sufficient skill is acquired.

    \textbf{Trust.} 
    Overall, we did not see any significant effects for trust level \ie{Trust contrasts of Partner, Partner $\times$ ICRP, and Partner $\times$ Order in Table~\ref{tab:results-all}}.
    However, \revi{as reported in Fig.~\ref{fig:result-trust}(b),} the relative trust survey revealed \revi{a significant Partner $\times$ ICRP effect} where participants towards the extrema of ICRP tend to trust \ac{RS-ToM} more while medium ICRP participants trusted \ac{EUT}. 
    This partially supports \ref{h:trust} where higher trustworthiness is only observed for \ac{RS-ToM} at the extrema of ICRP. 
    This was especially true with individuals who are more risk-averse.

    \textbf{Trust Adjustment.} 
    \revi{
    For trust adjustment \dtrust, we observed a significant effect of \partner{} $\times$ f\textsuperscript{2}(\game). 
    Figure~\ref{fig:result-trust}(c) shows \ac{RS-ToM} maintaining more positive \dtrust across all ICRP clusters. 
    While we find support for \ref{h:dtrust}, 
    Fig.~\ref{fig:result-trust}(c) also shows that the difference in \dtrust between RS-ToM and EUT appears strongest at low ICRP and is attenuated as ICRP increases.
    This describes the significant \partner{} $\times$ f\textsuperscript{2}(\game) $\times$ ICRP effect which supports \ref{h:rsdtrust}.
    These results align with prior work showing low \ac{RTP} individuals trust more overall \cite{ferronato2020does,cummings2010supporting} which affords a higher diagnostic bandwidth for trust adjustment that can be used to describe this observation of attenuation. 
    Alternatively, this could be explained by \ac{RS-ToM} mitigating the heightened perceived consequences \ie{increased \ac{PSR}} of not following their preferred, risk-averse strategy. 
    In either case, this suggests that an \ac{RS-ToM} can build or attenuate degradation of trust more easily with risk-averse individuals while risk-seeking users may be harder to keep in a favorable trust trajectory even when the agent adapts.    
    }

    \textbf{Negativity and Stabilization.} 
        Analysis of $|\Delta\text{Trust}|$ revealed no significant evidence of negativity bias \revi{(as seen by no significant contrasts of Partner, Partner $\times$ ICRP, or Partner $\times$ Order in Table~\ref{tab:results-all})}. Thus, there is no support for \ref{h:negativity}.
        A likely explanation is that using EUT as a proxy for ``failure'' is coarse and provides diffuse, subjective observations when compared to the salient failure events used in the original definition \cite{yang2022trust}.
        
        In contrast, the significant \partner{}~$\times$~f\textsuperscript{1}(\game) interaction shows that trust stabilized more rapidly with RS-ToM: adjustment magnitudes contracted across games with RS-ToM ($M = -0.24$ slope) but remained flat to slightly increasing with EUT ($M = 0.09$ slope).
        Moderation by ICRP \revi{(\partner{}~$\times$~f\textsuperscript{1}(\game) $\times$ ICRP)} shows us that stabilization advantages concentrate at the extremes (MD $= -0.61$ low; MD $= -0.98$ high) with little difference at medium ICRP (MD $= 0.09$), mirroring the quadratic Partner~$\times$~ICRP effect on relative trust reported in Sec.~\ref{sec:results-trust}. Taken together, these results support \ref{h:stabilization}, albeit with advantages being more pronounced at the extrema of ICRP.  
        \revi{
        Paired with the low difference in medium ICRP,  this suggests that alignment appears to reduce trust volatility for participants who depart from the noisy-rational assumptions in either direction.
        Viewed through the continuity and stabilization properties of trust dynamics \cite{yang2022trust,guo2021modeling}, this is explained by an aligned (RS-ToM) partner supplying expectation-consistent evidence in each game which allows the trust state to settle, whereas persistent strategy mismatch (EUT) sustains re-evaluation upon evident misalignment. 
        }

    \textbf{Process-Level Outcomes.}
    Finally, we deduce that RS-ToM primarily operates on process-level constructs instead of performance-level ones. 
    This is because reward results indicate that \ac{RS-ToM} led to no significant performance losses overall.
    When considering heterogeneity of reward across ICRP, if trust tracked performance-level constructs alone, high ICRP participants (who earned higher rewards) should have greater trust adjustments than low ICRP participants --- yet low ICRP participants show the most positive \dtrust. \revi{This can be qualitatively observed by Fig.~\ref{fig:result-trust}(c) not tracking Fig.~\ref{fig:result-perf}(b).}
    Intuitively, this implies that process-level constructs likely account for this discrepancy. This is further supported by C-ACT where we observe higher coordination fluency, a process-level construct, when \ac{RS-ToM} interacts second.